\documentclass[runningheads]{llncs}
\usepackage[T1]{fontenc}
\usepackage[utf8]{inputenc}
\usepackage{graphicx}
\usepackage{booktabs}
\usepackage{tikz}
\usetikzlibrary{arrows.meta,positioning,shapes.geometric,fit}
\usepackage{xcolor}
\usepackage[hidelinks]{hyperref}
\usepackage{url}

\newcommand{\sys}{VerbaOnto}
\newcommand{\code}[1]{\texttt{#1}}

\begin{document}

\title{\sys: Quote-Pinned Review Decisions for LLM-Built Agent Ontologies}
\titlerunning{\sys: Quote-Pinned Review Decisions}

\author{Mai Thi Kim Ngan}
\authorrunning{M. T. K. Ngan}
\institute{Quantum -- AI -- Cybersecurity Institute (QACI), FPT Corporation,\\
Ho Chi Minh City, Vietnam\\
\email{maithikimngan88@gmail.com}}

\maketitle

\begin{abstract}
LLMs can draft an ontology for an AI agent from business documents, but a
human approval of a drafted element is only as good as the text it was
checked against, and that text changes. We present \sys{}, an open-source web
application in which an LLM proposes entities, attributes, relations, states,
internal rules and regulations from Vietnamese documents and legacy database
schemas; every element must carry a verbatim quote that code finds in the source by
string matching, every element needs a recorded human decision before an agent
sees it, and agents read only numbered, frozen versions through a read-only MCP
server. Each element pins the SHA-256 hash of the document it quotes. When a
document is re-uploaded and the reviewer runs an update, \sys{} diffs the old and new text by line, relocates every
quote, reopens exactly the approved elements whose quote was changed or deleted,
keeps all other decisions, and sends only the changed regions to the LLM.
On a synthetic corpus with three simultaneous edits, it reopened 3/3 affected
elements with no false reopenings in three runs, while re-proposing from the whole
document produced 1--7 new elements from unchanged text that a reviewer would have
to check again. When a newly read document contradicts an existing element, the
element is flagged with the conflicting quote and cannot be approved without a written
justification; on 15 planted contradictions, relevance-based context selection plus an
ontology-wide conflict pass found 0.82 of them (0.47 for the baseline) with no
false alarms on distractors. All evaluation results come from a self-authored corpus and LLM or
simulated reviewers; we make no claim yet about real reviewers or real documents.
\end{abstract}

\section{Introduction}

Agents built on large language models (LLMs) often answer business questions
wrongly because they lack context: which objects exist, how they relate, and which
rules apply. An ontology records that context, and recent work generates ontologies
with LLMs from documents or relational schemas~\cite{rigor,groil,evoontology,talukder}.
Deploying such an ontology behind a production agent raises three questions: where in
the source does an element come from, who is accountable for it being right, and is
the agent reading an approved version or a draft? Existing systems answer each
question separately: per-element provenance~\cite{rigor,groil,aevs,lmkg,edgequote},
accept/edit/reject review~\cite{yang,plantmemory,colrows}, or ontology serving over the
Model Context Protocol (MCP)~\cite{evoontology,plantmemory,autoontology,colrows}.

\sys{} combines the three behind four code-enforced rules: (1)~an element whose quote
cannot be found in the source is rejected; (2)~the machine only proposes, every element
needs a recorded human decision, later runs never overwrite one, and contradictions
become flags rather than edits; (3)~over MCP, agents see only frozen versions and receive
``not in the ontology'' instead of a guess; (4)~searches that fail are returned to the
reviewer as gaps. Each rule exists elsewhere (Table~\ref{tab:related}); the commercial,
closed-source Colrows~\cite{colrows} covers most of them. What we target is a question
these systems leave open: \emph{how long does a human decision stay valid?} Business
documents change with new regulations, and documents of the same company contradict one
another. Because \sys{} ties every decision to a quote and to the hash of the document
containing it, it knows exactly which decisions a document change invalidates
(Sect.~\ref{sec:update}), and it forces a written justification instead of letting the
machine pick a side when documents disagree (Sect.~\ref{sec:conflict}). The system targets
Vietnamese enterprises: Vietnamese process documents, legacy systems (e.g., Visual
Basic~6) whose domain knowledge lives in table and column names, and reviewers who are
domain staff, not engineers. Code (MIT licence) is at
\url{https://github.com/Maithikimngan/ontology}.

\section{System}

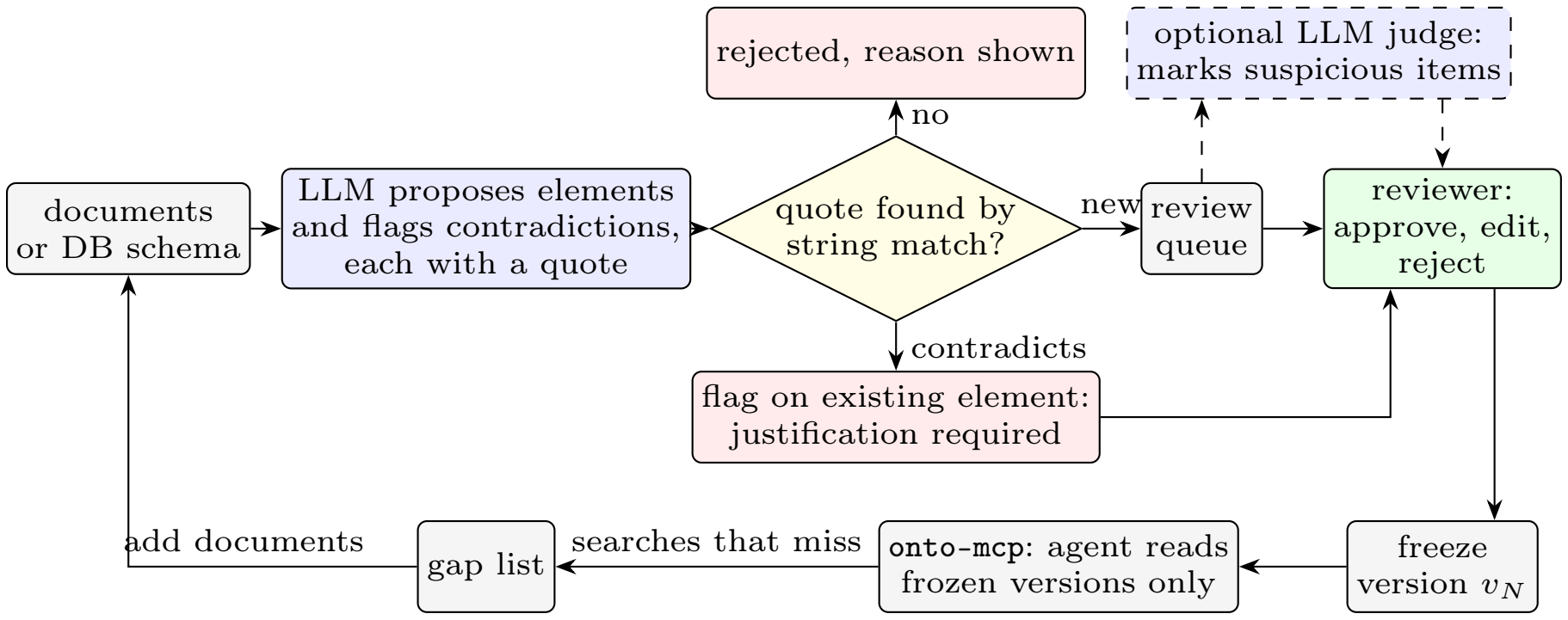
\begin{figure}[t]
\centering
\begin{tikzpicture}[
  font=\scriptsize,
  box/.style={draw, rounded corners=2pt, align=center, minimum height=7mm, inner sep=2pt, fill=gray!8},
  llm/.style={box, fill=blue!8},
  hum/.style={box, fill=green!10},
  bad/.style={box, fill=red!8},
  dec/.style={draw, diamond, aspect=2, align=center, inner sep=0pt, fill=yellow!12},
  ar/.style={-{Stealth[length=1.6mm]}}]
\node[box] (doc) at (0.6,0) {documents\\or DB schema};
\node[llm] (prop) at (3.35,0) {LLM proposes elements\\and flags contradictions,\\each with a quote};
\node[dec] (match) at (6.5,0) {quote found by\\string match?};
\node[box] (queue) at (8.85,0) {review\\queue};
\node[hum] (rev) at (10.7,0) {reviewer:\\approve, edit,\\reject};
\node[bad] (rej) at (6.5,1.35) {rejected, reason shown};
\node[llm, dashed] (judge) at (9.75,1.35) {optional LLM judge:\\marks suspicious items};
\node[bad] (flag) at (6.5,-1.45) {flag on existing element:\\justification required};
\node[box] (freeze) at (10.7,-2.6) {freeze\\version $v_N$};
\node[box] (mcp) at (7.75,-2.6) {\code{onto-mcp}: agent reads\\frozen versions only};
\node[box] (gap) at (3.35,-2.6) {gap list};
\draw[ar] (doc) -- (prop);
\draw[ar] (prop) -- (match);
\draw[ar] (match) -- node[right]{no} (rej);
\draw[ar] (match) -- node[above]{new} (queue);
\draw[ar] (match) -- node[right]{contradicts} (flag);
\draw[ar] (queue) -- (rev);
\draw[ar, dashed] (queue.north) -- (queue.north |- judge.south);
\draw[ar, dashed] (rev.north |- judge.south) -- (rev.north);
\draw[ar] (flag.east) -| ([xshift=-4mm]rev.south);
\draw[ar] ([xshift=4mm]rev.south) -- ([xshift=4mm]rev.south |- freeze.north);
\draw[ar] (freeze) -- (mcp);
\draw[ar] (mcp) -- node[above]{searches that miss} (gap);
\draw[ar] (gap.west) -| node[pos=0.3, above]{add documents} (doc.south);
\end{tikzpicture}
\caption{The loop. LLMs appear only in the proposer and the optional judge; both inform the
reviewer. Accept/reject decisions are made by code (string matching) and by people.}
\label{fig:loop}
\end{figure}

\sys{} is a single-process FastAPI application that stores state in JSON and YAML files
and serves a static HTML interface. Fig.~\ref{fig:loop} shows the path of one element.

\paragraph{Proposal and quote gate.} Documents (\code{.md}, \code{.txt}, text
\code{.pdf}, \code{.docx}) are split into chunks of about 60{,}000 characters; schema text
goes in chunks of at most 40 lines. For each chunk one LLM call returns up to 60 JSON
elements of six kinds (entity, attribute, relation, state, internal rule, legal
regulation), each with an identifier, name, definition, quote, and one of three
confidence levels. The prompt lists up to 200 existing elements so the model does not
re-propose them. The provider is configurable (Claude CLI or API, or any
OpenAI-compatible server, including self-hosted models). A deterministic check rejects an
element whose quote is not found in the named document (or, if the named file does not
exist, in any document of the run): first by exact substring, then after NFC normalisation,
whitespace collapsing and straightening of curly double quotes and right single quotes; quotes
shorter than 8 characters count as not found, and relations pointing to a missing
identifier are rejected too. The check costs no model call and is reproducible. It does
not check meaning; that is the reviewer's job.

\paragraph{Review and conflict flags.} A reviewer can approve, edit (name and
definition), reject or reopen an element; every action appends who and when, and an edit also
records the prior value. A bulk-approve button skips elements that need a justification. When a later
document contradicts an existing element, the model reports a flag with the element's
identifier and a verbatim quote; the flag's quote passes the same gate, the element itself
is not modified, and approving or editing a flagged element is refused until the reviewer
writes a justification, which closes the flag. Re-running the proposal skips identifiers
that already exist, including rejected ones, so human decisions are never overwritten.

\paragraph{Freezing and serving agents.} Approved elements are frozen into numbered
versions ($v_1, v_2, \ldots$) that can be diffed and downloaded. The stdio MCP server
\code{onto-mcp} exposes four read-only tools (list, search, view, related) over frozen
versions only; an empty result returns ``not in ontology version $v_N$''. Viewing an element
returns its file, line and quote, plus any open contradiction with the other document's
quote. Searches with no result are logged, and the last 30 days of misses that still miss
on the latest version are shown to reviewers as a gap list. Outside MCP, the
application also writes an \code{approved.yaml} file that includes approved but not yet
frozen elements; an agent reading that file directly bypasses the freezing step. Frozen
versions are also exported as RDF: SKOS concepts with PROV-O provenance nodes (file, line, quote, hash),
checked by a SHACL shape set, and as a minimal OWL~2 file sharing the same IRIs: entities
become classes, relations between two entities object properties with domain and range, and
attributes datatype properties. Because attributes do not record their owning entity, a domain
is written only when it can be derived through column mappings, and a range only when the SQL
type maps to an XSD datatype of the OWL~2 datatype map. On two workspaces with document-to-schema mappings
(the corpus of Sect.~3, and 20 Odoo~17 documentation pages with the 52-table Odoo schema),
with all business elements auto-approved and mappings approved against a mapping answer
key written beforehand by LLM agents (not by people), the export had 20 classes, 6/6 object properties with domain
and range, and 3/4 datatype properties with a domain (3/4 with a range) for the first corpus,
and 36 classes, 25/25, 8/21 and 11/21 for the second. The OWL file has so far been
checked only with rdflib, not with Prot\'eg\'e or an OWL reasoner.

\paragraph{From database schemas.} Table and column names, types, keys and comments are
read from \code{.sql}, \code{.csv}, \code{.json}, or a live database through a database MCP
server, using two fixed \code{SELECT} statements over system catalogues. Each schema
element becomes one line of text (e.g., \code{COLUMN tbl\_KH.MaKH: int, primary key})
that goes through the same proposal, quote gate and review as prose.

\paragraph{Quote pinning and update by diff.}\label{sec:pin} Each proposal run stores the
text of every document under its SHA-256 hash, and every element records that hash, which
travels into frozen versions. Re-uploading a document by itself only warns: each
element card reports whether its quote was removed, moved, or its document deleted, without
changing any status. When the reviewer then runs \emph{update from the new version}, \sys{}
diffs the new text against the last text the machine read, line by line, and relocates each
element's quote. An element whose quote survived gets its line number and document hash
updated. An element whose quote is gone from its place receives a ``document changed'' flag
and returns to the review queue. Only the changed regions are sent to the model, which is
asked to re-propose the elements that lost their quote under the same identifiers; a
re-proposed element carries a quote found in the new text, its flag is closed, and it waits
for ordinary review, while an element that was not re-proposed keeps its open flag, so
re-approving it requires a justification. Decisions a reviewer made for a given document
hash are not reopened by later runs, and a decision sent against a stale view of an element
that has just been reopened or re-proposed is refused (HTTP~409).

\section{Demonstration}

Visitors walk through a synthetic corpus for a fictitious company offering tax-filing
services to Vietnamese household businesses: two process documents, an internal policy and
a legacy \code{.sql} schema (8{,}609 characters in total), written by us with LLM assistance; two
documents deliberately give different invoice deadlines (the 5th vs.\ the 10th of the
month). A recorded run (2026-12-01) went as follows. (1)~Create a domain, upload the
documents, read 6 tables from the schema. (2)~Propose with the judge enabled: 146 elements,
none rejected, 5 flags, the judge marked 1 element as suspicious. (3)~Open ``Invoice
deadline'': the card shows the original quote and, in red, the contradicting quote;
\emph{Approve} stays locked, and the API refuses it, until a justification is written.
(4)~Open ``Employee'', whose quote is the schema line \code{TABLE tbl\_NV (table, 4
columns)}; 39 elements came from the schema. (5)~Open the element the judge doubted and edit
its definition; the judge's note disappears because it referred to the old text.
(6)~Bulk-approve 28 entities (26 approved, 2 skipped for needing a justification) and
re-run: no prior decision changes. (7)~Freeze $v_1$ (29 elements) and $v_2$ (83) and diff
them. (8)~Ask an agent connected to \code{onto-mcp} for the invoice deadline (it answers the
10th, citing quote, file, line, version and the reviewer's justification) and for a price
the documents never state (it answers that version $v_2$ has no such price); the missed
keyword appears in the gap list. (9)~Re-upload the policy without the deadline sentence: the
four elements quoting it report that their quote is gone and link to the text as proposed.
Because model output varies, the live demo opens a workspace saved after step~2.

\section{Evaluation}

All numbers come from result files in \code{paper/experiments/ket-qua/} in the
repository; the script \code{tong\_hop.py} prints each with its source file and key, except
the tally of 1{,}249 proposals and the breakdown of rejected elements in tn13, which are
counted from per-run and per-item records in the same directory. The proposer is Claude Code's default model; ``mean
$\pm$ s.d.'' is over independent runs. The corpus is the synthetic one above, so the numbers
describe behaviour on this corpus, not on real documents.

\paragraph{Update after a document change (tn12).}\label{sec:update} On a copy of the
approved ontology (146 elements), we edited one process document in three places at once:
changed a number inside a quoted sentence, inserted a new 5-line paragraph, and deleted a
4-line block quoted by 2 elements. The answer key (3 elements to re-review) was computed
from quote positions beforehand. The baseline re-proposes from the whole document with the
same prompt frame, on another copy.

\begin{table}[t]
\centering
\caption{Update by diff vs.\ re-proposing the whole document ($n=3$).}
\label{tab:update}
\begin{tabular}{lcc}
\toprule
 & Update by diff & Whole document \\
\midrule
Elements needing re-review found & 3/3, 0 missed, 0 extra & no mechanism \\
Approved elements reopened & 3 (exactly those) & none \\
Cost per run (USD) & $0.144 \pm 0.073$ & $0.169 \pm 0.081$ \\
New elements proposed & $12.3 \pm 0.6$ & $15.7 \pm 2.5$ \\
New elements from unchanged text & 0, 0, 1 & 7, 4, 1 \\
\bottomrule
\end{tabular}
\end{table}

On this short document the cost saving is small (cost ratio $0.85 \pm 0.05$), because fixed
instructions and the existing-element list take about 18{,}000 characters per call while the
document part only falls from 2{,}601 to 1{,}754 characters. The gain is in review work:
update by diff finds exactly the three elements to recheck and almost never proposes
elements from unchanged text, whereas re-proposing the whole document adds 1--7 such
elements per run.

\paragraph{Planted contradictions (tn11).}\label{sec:conflict} To the same approved
ontology we added a document of 20 sentences: 15 contradict an existing element (8 target
elements beyond position 60 in storage order, i.e., outside what the model is shown) and
5 are near-duplicates that contradict nothing. The answer key and test document were written before running;
after the first run, an independent review led us to add secondary targets to the answer key
and rewrite two distractor sentences, after which all conditions were rerun.
With the first 60 stored elements in the prompt (baseline), recall was $0.47 \pm 0$; it
found no contradiction against elements outside those 60. Selecting the 60 most relevant
elements (word overlap of name and definition with the chunk) gave $0.67 \pm 0$, and adding
an ontology-wide conflict pass gave $0.82 \pm 0.04$ ($n=3$). Precision was 1.00 and 0/5
distractors were flagged in every condition. Relevance selection dropped 3 of 7 targets
inside the first 60, because long definitions full of common words crowd out short,
specific ones; we did not tune the scoring on this test set.

\paragraph{The quote gate with a small local model (tn13).} With Claude models the gate
rejected nothing: 1{,}249 proposals over ten runs had no bad quote, partly because clean,
LLM-assisted text is easy to quote verbatim. With Qwen2.5-7B-Instruct (Q4\_K\_M, llama.cpp,
temperature 0, at most 20 elements and 6{,}144 tokens per call) through the same
OpenAI-compatible path, three earlier attempts each hit a repetition loop and were stopped;
the fourth run completed with 22 accepted elements, 20 rejected for their quote, 7 rejected
by structural checks (dangling relation, invalid kind, duplicate identifier within the run)
and 7 skipped as duplicates of existing identifiers. A second model (Claude Opus~5.5) labelled every
element once, without human checking: of the 20 rejections, 15 had empty or fabricated
quotes for concepts absent from the corpus (about 4 distinct concepts, 11 being repeats of
one identifier), 4 were wrongly rejected paraphrases of a real foreign key, and 1 was
partly right; of the 22 accepted elements, 12 were correct, 9 wrong and 1 useless. The gate
stops ungrounded elements; it does not catch wrong meanings attached to real quotes, which
is left to the reviewer.

\paragraph{Agent answers (tn9).} An agent (Claude Sonnet~5.5) answered 32 answerable and
10 unanswerable questions with four context sources: the ontology after review, BM25
retrieval over chunks (4 chunks), the ontology with every element auto-approved, and the
latter with contradiction warnings hidden. Correct answers out of 32 were 28, 30, 31 and 29;
no condition fabricated an answer to the 10 unanswerable questions. Two caveats dominate:
the review was \emph{simulated} by an LLM, which rejected 13 elements including four core
ones, and the reviewed condition failed all three questions depending on those four, on top
of one question that the auto-approved condition also missed; answers were graded by
another model (Claude Opus~5.5); and with $n=1$,
differences of 1--3 questions do not support any ranking.

\section{Related Work}

\begin{table}[t]
\centering
\caption{Closest systems. P: per-element source; D: a deterministic check gates LLM-proposed elements; H: human
decision per element; F: agents served frozen versions only; C: approved elements reopened at
quote level when the source changes. ``?'': not stated in what we read.}
\label{tab:related}
\footnotesize
\setlength{\tabcolsep}{3.5pt}
\begin{tabular}{lcccccl}
\toprule
System & P & D & H & F & C & Note \\
\midrule
RIGOR~\cite{rigor} & yes & no & no & ? & ? & LLM judge \\
AEVS~\cite{aevs}, LMKG~\cite{lmkg} & yes & partly & no & no & ? & LLM after matching \\
Every Edge\ldots~\cite{edgequote} & yes & partly & no & no & ? & LLM vote after matching \\
Plant Memory~\cite{plantmemory} & yes & partly & yes & no & no & rules first; value-level \\
Auto Ontology~\cite{autoontology} & yes & partly & yes & no & no & schema-level, planned \\
Colrows~\cite{colrows} & ? & ? & yes & yes & ? & quote check in Q\&A only \\
Collate~\cite{collate} & ? & ? & ? & ? & no & releases are frozen \\
\sys{} & yes & yes & yes & yes & yes & SHA-256 pin, line diff \\
\bottomrule
\end{tabular}
\end{table}

Deterministic quote matching exists in AEVS~\cite{aevs}, LMKG~\cite{lmkg} and Every Edge
Needs a Quote~\cite{edgequote}; all three place an LLM after the match to keep or drop an
element, whereas here that decision belongs to a person. Plant Memory~\cite{plantmemory} is
the closest paper in shape: a review queue that keeps decisions across rebuilds, MCP serving,
gap questions, and an LLM as non-overriding second reader. The closest system overall is
Colrows~\cite{colrows}, a closed commercial product without a paper, which proposes terms
from schemas and documents, versions them, serves agents over MCP, opens requests for agent
misses and definition conflicts, and checks verbatim quotes in its document Q\&A. We
therefore do not claim these stages as new. Routing contradictions to people rather than
resolving them automatically appears in Knowledge Pull Requests~\cite{kpr} and
SAGE~\cite{sage}; pinning a quote to a hashed source appears in Warranted
Extraction~\cite{warranted} and in~\cite{edgequote}; COATER~\cite{coater} hands ontology parts
challenged by changing external resources to people. What we found in none of the systems we
read is the last column of Table~\ref{tab:related}: pinning each element to the hash of its
document, diffing old and new text by line, relocating every quote, and reopening exactly the
approved elements whose quote changed. Plant Memory, Colrows and Auto Ontology reason at the
level of values or schemas, not sentences. This claim is bounded by what we read: full text
for some systems, abstracts or product documentation for others.

\section{Limitations}

A found quote does not make an element right; the string match only guarantees that the
quote exists, and the 8-character threshold is low. Flags depend on the model noticing a
contradiction, and the model sees at most 200 existing elements with the first 120
characters of each definition. Reviewers can only edit names and definitions: they cannot add
elements by hand, merge duplicates, or rewire relations, and duplicates are detected by
identifier only. The output is a lightweight ontology: six element kinds and labelled
relations, without class hierarchy, axioms or consistency checking; the OWL export carries only
classes, properties, domains and ranges. Documents are sent
verbatim to the chosen model provider, and prompt-injection text inside documents is not
filtered. Above all, every evaluation number in Sect.~4 comes from a self-authored corpus and one
to three runs per experiment, with LLM labelling or a simulated reviewer; how much effort review costs, whether
reviewed ontologies make agents more accurate, and how many gaps close per version remain to
be measured with real documents and real reviewers.

\end{document}